\documentclass{article}

\usepackage[main, final]{neurips_2026}

\usepackage[utf8]{inputenc}
\usepackage[T1]{fontenc}
\usepackage{hyperref}
\usepackage{url}
\usepackage{booktabs}
\usepackage{amsfonts}
\usepackage{nicefrac}
\usepackage{microtype}
\usepackage{xcolor}
\usepackage{graphicx}
\usepackage{subfigure}
\usepackage{colortbl}
\usepackage{array}
\usepackage{enumitem}
\usepackage{soul}
\usepackage{amsmath}
\usepackage{amssymb}
\usepackage{mathtools}
\usepackage{amsthm}
\usepackage{placeins}
\usepackage[capitalize,noabbrev]{cleveref}

\setlist[itemize]{itemsep=1pt,topsep=2pt}
\sethlcolor{yellow}
\definecolor{tablegray}{RGB}{240,240,240}
\definecolor{tableyellow}{RGB}{255,250,205}

\theoremstyle{plain}
\newtheorem{theorem}{Theorem}[section]

\newtheorem{lemma}[theorem]{Lemma}

\theoremstyle{definition}

\theoremstyle{remark}

\title{FedIBS: Federated Vision-Language Adaptation via Intrinsic Bias Selection}

 \author{Xiaoming Wu$^{1,2,3}$, Wei Wenyu$^{1,2,3}$, Xin Wang$^{1,2,3,*}$, Ming Yang$^{1,2,3}$\\\parbox{0.92\linewidth}{\normalfont\centering
    $^{1}$Key Laboratory of Computing Power Network and Information Security, Ministry of Education, Shandong Computer Science Center, Qilu University of Technology (Shandong Academy of Sciences), Jinan, China}\\
  \parbox{0.92\linewidth}{\normalfont\centering
    $^{2}$Shandong Provincial Key Laboratory of Industrial Network and Information System Security, Shandong Fundamental Research Center for Computer Science, Jinan, China}\\
  \parbox{0.92\linewidth}{\normalfont\centering
    $^{3}$ Quan Cheng Laboratory, Jinan, China}\\
    }

\begin{document}

\maketitle
\begingroup
\renewcommand{\thefootnote}{\fnsymbol{footnote}}
\footnotetext[1]{Corresponding author (Email: xinwang@qlu.edu.cn).}

\endgroup
\begin{abstract}
Federated adaptation of large vision-language models (VLMs) is appealing for privacy-sensitive applications but must contend with client data heterogeneity, strict communication budgets, and on-device inference constraints. Recent methods predominantly introduce additive adaptation interfaces, such as learnable prompts or adapter modules, which attach extra trainable components to the frozen backbone, inflating both parameter counts and inference latency. We challenge this additive paradigm and ask: can robust federated VLM adaptation be achieved through a compact intrinsic interface alone? We answer this question with \textbf{FedIBS} (Federated Intrinsic Bias Selection), a module-free framework that fine-tunes only the biases in feed-forward network projections. FedIBS operates on existing backbone parameters and introduces zero additional inference cost. 
To make such compact intrinsic adaptation viable under heterogeneous clients, we further propose a Fisher-guided progressive masking mechanism that disentangles shareable and personalized bias blocks. Each client retains personalized blocks locally and communicates only the shareable subset for aggregation, enabling sparse communication while preserving client-specific adaptation.
Extensive experiments on diverse datasets and heterogeneity settings demonstrate that FedIBS consistently outperforms recent federated prompt- and adapter-based baselines in both personalization and generalization, all while achieving substantially lower communication cost.
\end{abstract}

\section{Introduction}
\label{submission}

Adapting large vision-language models (VLMs) in federated settings is increasingly important for privacy-sensitive applications, yet it poses a multifaceted challenge. 
Foundation models such as CLIP offer highly transferable representations and strong zero-shot generalization~\cite{radford2021learningtransferablevisualmodels}, making them attractive for learning from decentralized data that cannot be centrally aggregated due to privacy, ownership, or communication constraints. Such data security and privacy concerns are also
prominent in AI-enabled smart manufacturing, where
heterogeneous data are exchanged across interconnected
systems~\cite{wang2025data_security}.  
However, the sheer scale of modern VLMs renders full-parameter fine-tuning impractical in federated environments where clients are often bandwidth- and resource-limited~\cite{mcmahan2017communication}. 
Federated VLM adaptation must therefore simultaneously satisfy three demands: adaptation effectiveness, communication efficiency, and deployment practicality.

Beyond efficiency, a more fundamental difficulty arises from heterogeneous client data, a hallmark of realistic non-IID federated settings~\cite{xu2022eyes,rieke2020future}. 
Clients may correspond to different institutions, devices, acquisition conditions, or user populations, resulting in substantial appearance variation in local visual distributions. 
Crucially, this heterogeneity tends to manifest far more strongly in visual observations than in semantic label spaces: 
clients may share the same class vocabulary while exhibiting markedly different image distributions. 
Hence, effective federated VLM adaptation must be not only parameter-efficient, but also capable of absorbing client-specific shifts. 

\begin{figure*}[t]
    \centering
    \vspace{-0.6em}
    \includegraphics[width=1.0\textwidth]{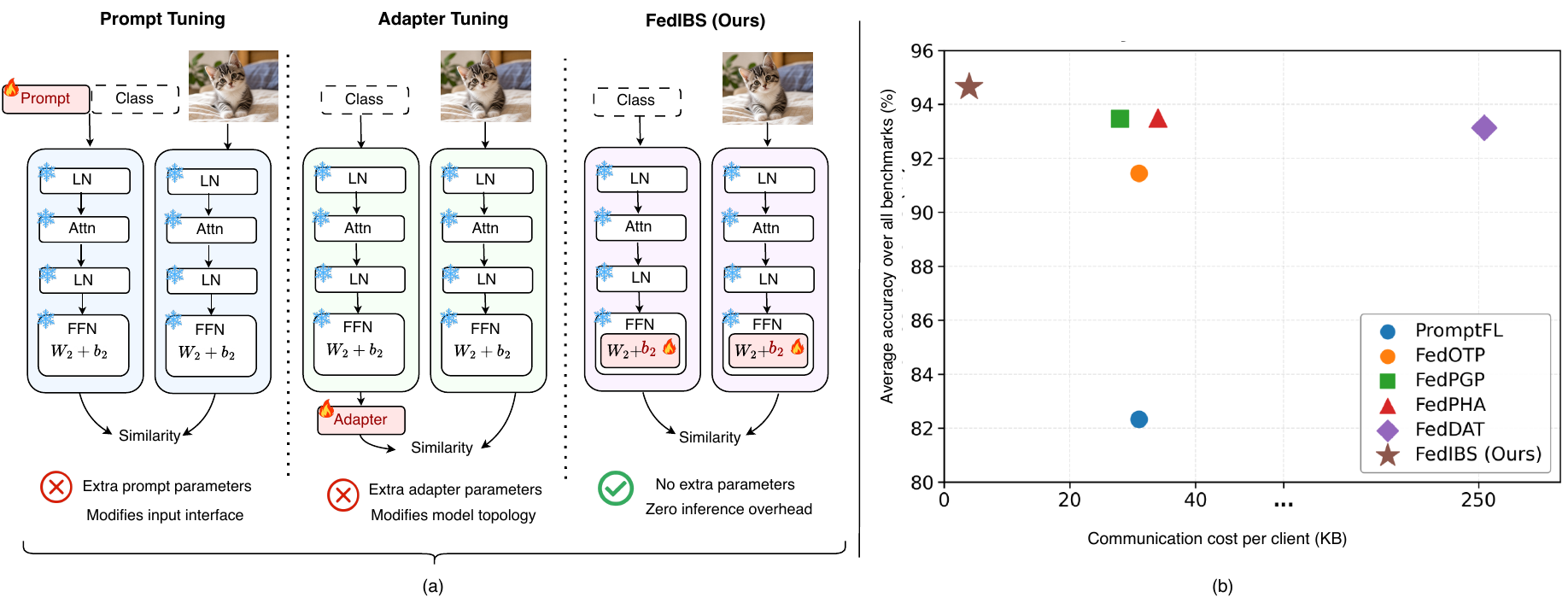}
    \caption{\textbf{Motivation and efficiency of FedIBS.}
    Panel (a) contrasts different adaptation interfaces: prompt tuning adds learnable prompt parameters and modifies the input interface, while adapter tuning inserts additional adapter modules and alters the model topology. 
    In contrast, FedIBS directly tunes intrinsic FFN output biases inside the pretrained CLIP encoders, introducing no additional modules or inference-time overhead.
    Panel (b) compares average accuracy across all benchmarks and communication cost per client, showing a favorable accuracy--communication trade-off achieved by communicating only the Fisher-selected shareable bias blocks.}
    \label{fig:intro}
    \vspace{-1.0em}
\end{figure*}

Most existing federated VLM adaptation methods follow an additive paradigm, introducing learnable prompts or adapter modules~\cite{bo2025fedmgp,fangfedpha2025,cui2024harmonizing,chen2024feddat}. 
In federated prompt tuning, trainable tokens are prepended to input embeddings; adapter-based methods insert lightweight modules inside the frozen backbone. 
While effective, these approaches alter the model interface or topology and  typically incur additional inference-time computation, which is undesirable for edge deployment. 
More importantly, they adapt VLMs primarily through external interfaces, leaving the pretrained backbone itself largely unchanged. 
Our empirical analysis reveals a deeper mismatch: prompt tuning induces substantial drift in text features but almost no drift in the visual backbone, indicating that it essentially reshapes the text-side interface while leaving internal visual representations untouched. 
This mismatch is critical because heterogeneous clients usually differ far more in their local visual distributions than in class semantics. 
The key bottleneck is therefore not simply reducing the number of trainable parameters, but designing an adaptation interface that can directly and efficiently reshape internal visual representations under heterogeneous local domains.
Figure~\ref{fig:intro} illustrates the interface-level distinction between additive adaptation and our method, as well as the resulting accuracy-communication trade-off.

Motivated by these observations, we ask: \emph{can federated VLM adaptation be achieved through a substantially more compact intrinsic interface that incurs zero inference overhead while directly operating on existing backbone coordinates?} 
Moving from additive modules to intrinsic bias blocks, however, does not by itself solve the sharing problem in federated learning. 
Even within a compact intrinsic subspace, different clients may rely on different bias blocks to fit their local visual distributions. 
Compactness alone thus does not determine which updates should be globally shared. 
Blindly aggregating all intrinsic updates risks overwriting client-specific knowledge and degrading personalization. 
A robust intrinsic federated adaptation method must answer a second question: \emph{which intrinsic bias blocks are genuinely shareable across clients, and which should remain personalized?}

To address both challenges, we propose \textbf{FedIBS} (Federated Intrinsic Bias Selection), a module-free framework that explores intrinsic federated adaptation through a minimal bias-only interface. 
FedIBS fine-tunes only the biases in the feed-forward network (FFN) projections of CLIP's encoders, directly operating on existing backbone coordinates without introducing new modules or extra inference latency. 
FedIBS locally adapts a compact FFN output-bias subspace, while Fisher-guided masking communicates only the shareable subset, reducing the communication cost to 4KB per client without introducing additional inference-time modules.
To make such compact intrinsic adaptation compatible with heterogeneous clients, FedIBS introduces a Fisher-guided progressive masking mechanism that disentangles personalized and shareable bias blocks. 
Each client retains personalized blocks locally and communicates only the shareable subset for aggregation, enabling sparse communication while preserving client-specific adaptability. 
In this way, FedIBS treats communication efficiency not as an isolated engineering objective, but as a natural consequence of selecting shareable bias blocks within a compact internal adaptation space.

Our contributions are summarized as follows:
\begin{itemize}
  \item We rethink federated VLM adaptation from the interface-design perspective and propose FedIBS, a module-free intrinsic framework that fine-tunes only FFN projection biases, achieving zero inference overhead and extreme parameter efficiency. 
  \item We introduce Fisher-guided progressive masking to partition intrinsic bias blocks into shareable and personalized subsets, enabling sparse communication while preserving local adaptation under client heterogeneity.
  \item Through extensive experiments across single-domain, multi-domain, and standard non-IID benchmarks, we demonstrate that FedIBS consistently outperforms recent prompt- and adapter-based baselines in both accuracy and communication efficiency. 
\end{itemize}

\section{Related Work}

\subsection{Parameter-Efficient Adaptation of Vision--Language Models}
Pretrained vision--language models such as CLIP~\cite{radford2021learningtransferablevisualmodels} are commonly adapted via parameter-efficient fine-tuning (PEFT), which updates only a small fraction of parameters. 
Existing PEFT methods for VLMs broadly fall into additive and intrinsic paradigms. Additive methods introduce extra trainable components, such as learnable prompts~\cite{zhou2022learning} or adapter modules~\cite{zhang2022tip,gao2024clip}, while keeping most backbone parameters frozen. In contrast, intrinsic approaches update existing model parameters without inserting new modules. Representative works like BitFit~\cite{zaken2022bitfit} and ClipFit~\cite{li2024clipfit} demonstrate that tuning only existing biases or normalization-related parameters can be highly effective while preserving the original architecture.
However, these methods are mainly designed for
centralized adaptation and do not address which
intrinsic bias blocks should be shared or kept
client-specific under federated heterogeneity.
FedIBS extends intrinsic PEFT to federated VLM
adaptation by coupling bias-only tuning with a
principled mechanism for client-aware block selection.

\subsection{Federated Adaptation of Vision--Language Models}
Federated learning enables decentralized VLM adaptation without sharing raw data, but the sheer size of modern VLMs makes direct tuning communication-intensive.
Consequently, recent federated VLM methods overwhelmingly resort to parameter-efficient strategies. Prompt-based approaches jointly optimize learnable tokens across clients and employ grouping, decomposition, alignment, or mixture-based designs to handle heterogeneity~\cite{guo2023pfedprompt,bo2025fedmgp,fangfedpha2025,cui2024harmonizing,li2024fedotp,singha2025fedmvp,wang2025empirical}. Adapter-based methods insert trainable modules into the backbone and often pair them with distillation or regularization to stabilize heterogeneous optimization~\cite{chen2024feddat,lu2023fedclip}. Despite their effectiveness, these works focus on aggregating and personalizing the newly introduced prompts or adapters; they do not investigate whether a compact set of pre-existing backbone coordinates can itself serve as the primary federated adaptation interface. 
This gap directly motivates FedIBS: 
a module-free intrinsic adaptation approach specifically for heterogeneous VLM clients.

\subsection{Sparse Communication and Personalized Federated Optimization}
FedIBS also connects to sparse communication and personalized federated learning, which aim to reduce transmission costs and mitigate heterogeneity by selectively sharing parameters or decomposing models into shared and local components~\cite{guastella2025sparsyfed,dinh2020pfedme,collins2021fedrep,shamsian2021pfedhn}. Related ideas also appear in sparse training and parameter selection, such as the Lottery Ticket Hypothesis~\cite{frankle2018lottery} and gradient-based parameter selection~\cite{zhang2024gradient}. Different from these works, FedIBS studies sparse and personalized optimization inside the compact intrinsic bias subspace of a pretrained VLM. 
The central question is not just which parameters are important, but which intrinsic bias blocks should be globally shared versus locally retained so that heterogeneous visual domains can be effectively accommodated.

\section{Methodology}
\label{sec:method}

\begin{figure*}[t]
  \centering
  \includegraphics[width=0.8\textwidth]{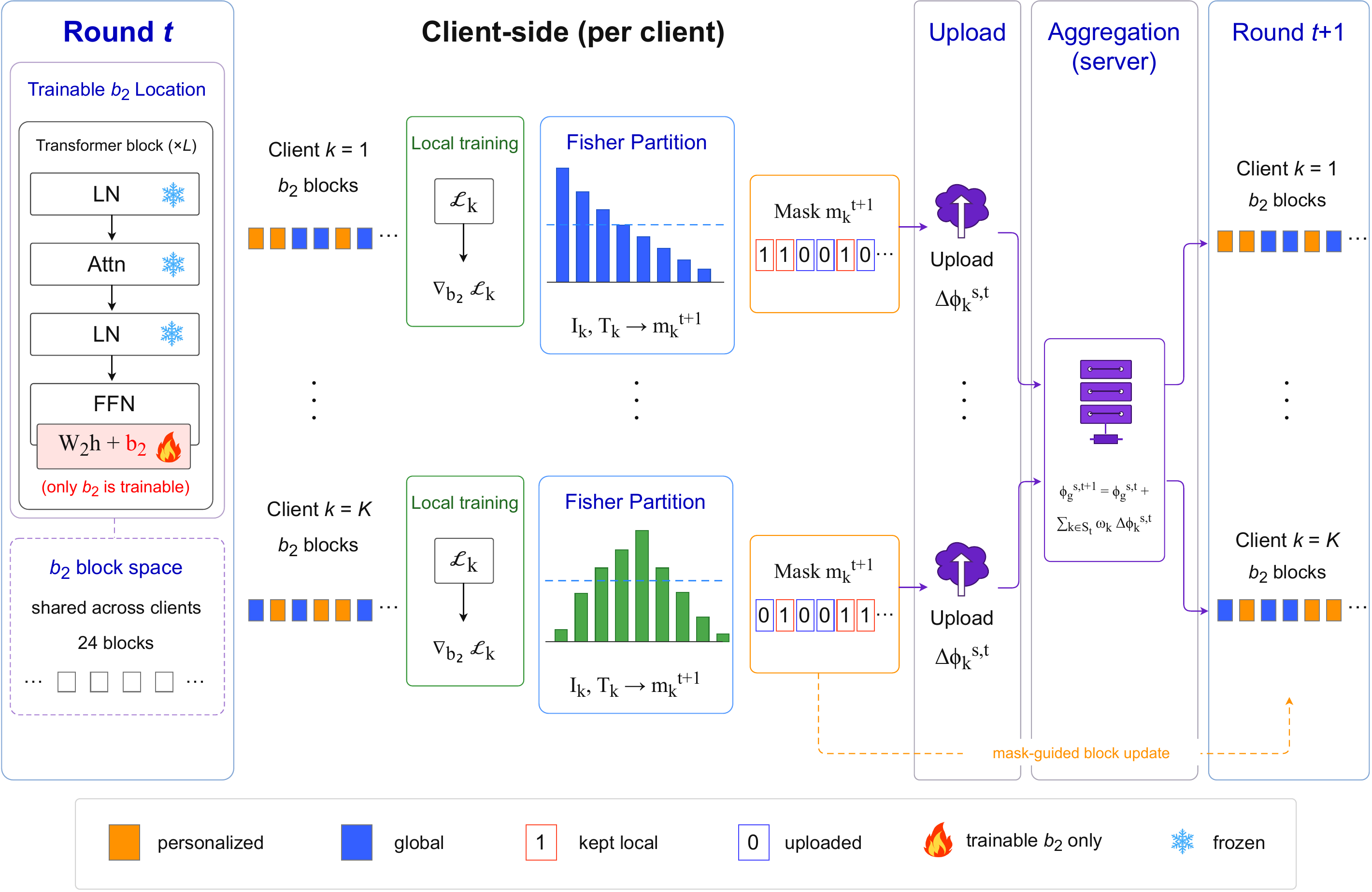}
  \caption{\textbf{FedIBS Overview.}
FedIBS employs Fisher-guided masking to partition
FFN output-bias blocks into shareable and
personalized subsets; the server aggregates only the shareable updates.}
  \label{fig:method_overview}
  \vskip -0.08in
\end{figure*}

We propose \textbf{FedIBS}, a module-free federated adaptation framework for vision-language models. 
FedIBS rests on two coupled design principles. 
First, we confine adaptation to a highly compact intrinsic subspace formed by the FFN output biases in CLIP's encoders, yielding a mergeable interface with zero additional inference cost. 
Second, to make such compact intrinsic adaptation compatible with heterogeneous clients, we partition the intrinsic bias blocks into \emph{shareable} and \emph{personalized} subsets via Fisher-guided progressive masking. 
Shareable blocks are regularized toward the global consensus and uploaded for aggregation, while personalized blocks remain local to preserve client-specific adaptation. 
Figure~\ref{fig:method_overview} illustrates the overall pipeline.

\subsection{Problem Definition}
\label{sec:prelim}

\noindent\textbf{CLIP with intrinsic bias adaptation.}
We consider a pretrained vision-language model composed of an image encoder $f_v(\cdot;\theta_v,\phi_v)$ and a text encoder $f_t(\cdot;\theta_t,\phi_t)$. Here $\theta=\{\theta_v,\theta_t\}$ denotes the frozen backbone parameters and $\phi=\{\phi_v,\phi_t\}$ denotes the trainable intrinsic parameters injected into a small subset of FFN projection biases. 
For an image $x$ and class prompts $\{t_c\}_{c=1}^{C}$, the probability of class $y$ is given by temperature-scaled cosine similarity:
\begin{equation}
p(y \mid x;\theta,\phi)
=
\frac{
\exp\big(\mathrm{sim}(f_v(x;\theta_v,\phi_v), f_t(t_y;\theta_t,\phi_t))/\tau\big)
}{
\sum_{j=1}^{C}\exp\big(\mathrm{sim}(f_v(x;\theta_v,\phi_v), f_t(t_j;\theta_t,\phi_t))/\tau\big)
},
\label{eq:clip_prob}
\end{equation}
where $\mathrm{sim}(\cdot,\cdot)$ denotes cosine similarity and $\tau$ is the temperature. 
For supervised adaptation, we minimize the cross-entropy loss:
\begin{equation}
\ell_{\mathrm{CE}}(\theta,\phi;\,x,y)
=
-\log p(y\mid x;\theta,\phi).
\label{eq:ce_loss}
\end{equation}
FedIBS freezes $\theta$ and optimizes only a compact intrinsic parameter set $\phi$, instantiated as FFN output biases (Sec.~\ref{sec:intrinsic_subspace}), which preserves the original architecture. 

\noindent\textbf{Federated setting.}
We consider $K$ clients, each of which holds a private dataset $\mathcal{D}_k$ with $n_k=|\mathcal{D}_k|$ samples; the total number of samples is $N=\sum_{k=1}^{K} n_k$. 
At communication round $t$, the server selects a subset of active clients $\mathcal{S}_t$, broadcasts the current global intrinsic parameters $\phi^{(t)}$, and aggregates the uploaded updates. 
The federated objective over $\phi$ is
\begin{equation}
\min_{\phi}\ \mathcal{L}(\phi)
=
\sum_{k=1}^{K}\frac{n_k}{N}\,
\mathbb{E}_{(x,y)\sim \mathcal{D}_k}
\big[\ell_{\mathrm{CE}}(\theta,\phi;\,x,y)\big].
\label{eq:fl_objective}
\end{equation}
At each communication round, selected clients initialize shareable bias blocks from the current global model while preserving their locally retained personalized blocks. Each client then performs $E$ local epochs to obtain its updated intrinsic parameters. 
FedIBS maintains a progressive blockwise partition of the intrinsic parameters and uploads only the updates of shareable bias blocks (Sec.~\ref{sec:fisher}). 
Let $\omega_k=\frac{n_k}{\sum_{\ell\in\mathcal{S}_t} n_\ell}$ denote the sample-size weight over active clients. 
The server updates the global intrinsic parameters as 
\begin{equation}
\phi^{(t+1)}
=
\phi^{(t)}
+
\sum_{k\in\mathcal{S}_t}
\omega_k\,\Delta\phi_k^{(t)},
\label{eq:fedavg_phi}
\end{equation}
where $\Delta\phi_k^{(t)}$ denotes the masked shareable update uploaded by client $k$.

The above formulation specifies the federated adaptation objective over $\phi$. 
We next describe how FedIBS chooses this intrinsic subspace and why FFN output biases provide a suitable adaptation interface under heterogeneous federated optimization.

\subsection{Intrinsic Bias Subspace Identification}
\label{sec:intrinsic_subspace}

A central question in federated adaptation is how to select a trainable subspace that is expressive enough for downstream alignment while remaining stable under heterogeneous data. 
FedIBS restricts the tuning interface to the FFN output projection biases. Specifically, each transformer block contains an FFN:
\begin{equation}
\mathrm{FFN}(h) = W_2 \, \sigma(W_1 h + b_1) + b_2,
\label{eq:ffn_form}
\end{equation}
where $W_1,W_2$ are weight matrices, $b_1,b_2$ are bias vectors, and $\sigma(\cdot)$ denotes the nonlinearity.
FedIBS freezes all backbone parameters and unlocks only the output projection bias $b_2$ across FFN blocks in both image and text encoders:
\begin{equation}
\phi \triangleq \{ b_2 \mid b_2 \in \mathrm{Bias}(\mathrm{FFN}_{\mathrm{proj}})\},
\qquad |\phi| \ll |\theta|.
\label{eq:phi_def}
\end{equation}

This choice yields a compact intrinsic adaptation interface with three advantages. 
First, tuning $b_2$ preserves the original architecture and incurs zero additional inference cost, since the updated biases are directly merged into the pretrained backbone. 
Second, $b_2$ shifts the FFN output before the residual connection, enabling lightweight modulation of intermediate representations.
Third, compared with higher-dimensional weight tuning, the bias-only interface reduces client-update variance and serves as an implicit structural regularizer under heterogeneous federated optimization.
From the perspective of domain shift, client-specific visual differences often manifest as systematic feature offsets; adjusting $b_2$ provides a lightweight way to compensate for such shifts while minimally perturbing pretrained semantics.

This compact subspace improves efficiency and stability, but does not determine which intrinsic bias blocks should be globally shared.
We next introduce a Fisher-guided partition mechanism to distinguish shareable and personalized bias blocks under heterogeneous local domains.

\subsection{Fisher-Guided Shareable and Personalized Partition}
\label{sec:fisher}

Under non-IID data, directly aggregating locally sensitive
parameters may interfere with client-specific adaptation.
FedIBS therefore partitions the intrinsic bias space into
shareable and personalized blocks using Fisher-guided
progressive masking. Specifically, CLIP ViT-B/16 contains
12 visual and 12 textual FFN output-projection bias vectors,
with 768 and 512 scalars per vector, respectively.
These 24 bias blocks, totaling 15,360 trainable scalars,
serve as the basic units for Fisher-guided selection
and parameter sharing.

\noindent\textbf{Blockwise Fisher Estimation.}
For client $k$ at round $t$, let
$\mathbf{g}_{k,s}^{(t)}$ denote the cross-entropy gradient
of the intrinsic parameters computed on local mini-batch
$s$, with $T_k$ mini-batches used for Fisher accumulation.
The sensitivity of bias block $B_j$ is estimated as
\begin{equation}
I_{k,j}^{(t)}
=
\frac{1}{T_k}
\sum_{s=1}^{T_k}
\left\|
\mathbf{g}_{k,s,B_j}^{(t)}
\right\|_2^2
=
\sum_{a\in B_j} I_{k,a}^{(t)},
\label{eq:fisher_derivation}
\end{equation}
where $I_{k,a}^{(t)}$ denotes the accumulated squared
gradient of scalar $a$ within block $B_j$.
Larger blockwise Fisher scores indicate greater
local loss sensitivity, providing a criterion for
identifying bias blocks that may benefit from
personalized retention. Fisher scores are accumulated
during local training and used to update the mask
for the following communication round.

\noindent\textbf{Progressive personalization mask.}
Each client maintains a binary block mask
$\mathbf{m}_k^{(t)}\in\{0,1\}^{24}$, where
$m_{k,j}^{(t)}=1$ assigns the entire block $B_j$
to the personalized subset $\mathcal{V}_k$,
while $m_{k,j}^{(t)}=0$ assigns it to the shareable
subset $\mathcal{U}_k$.
Starting from $\mathbf{m}_k^{(0)}=\mathbf{0}$,
the mask is progressively updated as
\begin{equation}
m_{k,j}^{(t+1)}
=
m_{k,j}^{(t)}
\lor
\mathbb{I}
\left(
I_{k,j}^{(t)}>\tau_k^{(t)}
\right),
\label{eq:mask_update_rule}
\end{equation}
subject to
$\|\mathbf{m}_k^{(t+1)}\|_0
\leq \lceil 24\alpha\rceil$.
Here $\tau_k^{(t)}$ is determined by Otsu
thresholding over the blockwise Fisher scores,
and newly selected blocks are limited by the
personalization budget. The mask is cumulative,
so previously personalized blocks remain local.
For the default $\alpha=0.8$, at most 20
of the 24 blocks are personalized.

\noindent\textbf{Local optimization with partition.}
Given $\mathbf{m}_k^{(t)}$, personalized blocks are
adapted locally, while shareable blocks are
regularized toward the global model through
a Fisher-weighted proximal term:
\begin{equation}
\mathcal{R}_k^{(t)}
=
\sum_{j=1}^{24}
\left(1-m_{k,j}^{(t)}\right)
\left(1+\widetilde{I}_{k,j}^{(t)}\right)
\left\|
\phi_{k,B_j}-\phi_{B_j}^{(t)}
\right\|_2^2,
\label{eq:prox_term}
\end{equation}
where $\widetilde{I}_{k,j}^{(t)}$ is the
min-max normalized blockwise Fisher score.
The overall local objective is
\begin{equation}
\mathcal{L}_k^{(t)}
=
\mathcal{L}_{\mathrm{CE}}
+\lambda_{\mathrm{prox}}\mathcal{R}_k^{(t)}
+\lambda_{\mathrm{kd}}\mathcal{L}_{\mathrm{KD}},
\label{eq:local_obj_full}
\end{equation}
with the CLIP-style feature distillation loss
\begin{equation}
\mathcal{L}_{\mathrm{KD}}
=
\big(1-\cos(\mathbf{s}_I,\mathbf{t}_I)\big)
+
\big(1-\cos(\mathbf{s}_T,\mathbf{t}_T)\big),
\label{eq:kd_loss}
\end{equation}
where $\mathbf{s}_I,\mathbf{s}_T$ and
$\mathbf{t}_I,\mathbf{t}_T$ denote student
and frozen-teacher image/text features, respectively.

\noindent\textbf{Sparse communication and local retention.}
Let $\widetilde{\mathbf{m}}_k^{(t)}
\in\{0,1\}^{15360}$ denote the scalar-level
expansion of the block mask. After local training,
client $k$ uploads only the shareable bias updates:
\begin{equation}
\Delta\phi_k^{(t)}
=
\left(\mathbf{1}
-\widetilde{\mathbf{m}}_k^{(t)}\right)
\odot
\left(
\phi_k^{(t,E)}-\phi^{(t)}
\right).
\label{eq:upload_delta}
\end{equation}
The server aggregates these masked updates
according to Eq.~\eqref{eq:fedavg_phi}.
Personalized block values and masks are retained
by each client across communication rounds,
while only shareable blocks are updated from
the server broadcast. The fixed block structure
also enables sparse transmission using a compact
24-bit mask without individual scalar indices.

Overall, FedIBS combines compact intrinsic
bias adaptation with Fisher-guided blockwise
personalization, allowing locally sensitive
parameters to be preserved while selectively
aggregating shareable knowledge.

\subsection{Theoretical Justification}
\label{sec:theory}

We provide theoretical justification for the two main
design choices of FedIBS: compact FFN output-bias
adaptation and Fisher-guided personalization.
The first result compares dimension-dependent
generalization upper bounds for different adaptation
spaces, while the second provides a local-quadratic
interpretation of Fisher-guided personalization.
Detailed proofs are provided in Appendix~\ref{app:theory}.

\paragraph{Bias-only intrinsic tuning reduces adaptation complexity.}
For any mixture coefficient $\lambda\in\Delta_K$,
define the mixed population and empirical distributions as
\[
D_\lambda=\sum_{k=1}^{K}\lambda_k D_k,
\qquad
\widehat{D}_\lambda
=\sum_{k=1}^{K}\lambda_k\widehat{D}_k.
\]
For a predictor $h$, we define the worst-case
federated generalization gap as
\begin{equation}
\varepsilon(h)
\triangleq
\sup_{\lambda\in\Delta_K}
\left|
L_{D_\lambda}(h)
-
L_{\widehat{D}_\lambda}(h)
\right|.
\label{eq:federated_gap}
\end{equation}

\begin{theorem}[Dimension-dependent generalization bounds]
\label{thm:bias_complexity}
Let $\mathcal{H}_b$ denote the hypothesis class
obtained by tuning only the FFN output bias
$b_2\in\mathbb{R}^{d}$, and let
$\mathcal{H}_{\mathrm{FFN}}$ denote the class
obtained by tuning the full FFN output projection
$(W_2,b_2)$, where $W_2\in\mathbb{R}^{d\times r}$.

Assume that each client has at least $n\geq 2$
independent and identically distributed training
samples, the loss is bounded and uniformly
Lipschitz with respect to the tunable parameters,
and the parameter spaces are contained in bounded
Euclidean balls. For a fixed number of clients $K$,
with probability at least $1-\delta$, the following
bounds hold simultaneously:
\begin{equation}
\begin{aligned}
\sup_{h\in\mathcal{H}_b}\varepsilon(h)
&\leq C\sqrt{
\frac{d\log n+\log(1/\delta)}{n}
},\\
\sup_{h\in\mathcal{H}_{\mathrm{FFN}}}\varepsilon(h)
&\leq C\sqrt{
\frac{(dr+d)\log n+\log(1/\delta)}{n}
},
\end{aligned}
\label{eq:complexity_bounds}
\end{equation}
where $C$ depends on the boundedness, Lipschitz,
norm, and fixed-client assumptions, but not on
the adaptation dimension or sample size.
\end{theorem}

Theorem~\ref{thm:bias_complexity} indicates that
bias-only tuning admits a smaller dimension-dependent
generalization upper bound than full FFN
output-projection tuning. The leading dimensional
terms scale as $\sqrt{d}$ and $\sqrt{dr+d}$,
respectively, differing by a factor of $\sqrt{r+1}$.
This provides a complexity-based motivation for
compact intrinsic adaptation, without implying
a corresponding ratio of realized generalization gaps.

\paragraph{Fisher-guided personalization.}
We next analyze the local loss incurred when
client-adapted bias parameters are synchronized
with the global model.

\begin{lemma}[Local synchronization sensitivity]
\label{lem:fisher_sensitive}
Let $L_k(\phi)$ denote the local objective of client $k$.
Suppose that around a local optimum $\phi_k^\star$,
the objective admits a second-order approximation
with Hessian $H_k$. For an FFN output-bias block $B_j$,
assume that the corresponding Hessian submatrix
can be locally approximated by the diagonal
empirical Fisher:
\[
H_{k,B_jB_j}
\approx
\operatorname{diag}
\left(\{I_{k,a}\}_{a\in B_j}\right).
\]
Then, for a sufficiently small perturbation
that synchronizes the complete block with
the global model, the local loss increase
is approximately
\begin{equation}
\Delta L_{k,B_j}
\approx
\frac{1}{2}
\sum_{a\in B_j}
I_{k,a}
\left(
\phi_a^{(t)}-\phi_{k,a}^{\star}
\right)^2.
\label{eq:fisher_sync_cost}
\end{equation}
\end{lemma}

Lemma~\ref{lem:fisher_sensitive} provides a local
geometric justification for Fisher-guided
personalization. Under the local quadratic
approximation, the Fisher-weighted deviation
between local and global bias parameters
characterizes the potential loss incurred
by global synchronization. This motivates
retaining locally sensitive bias blocks as
personalized parameters while aggregating
the remaining shareable blocks.

\section{Experiments}
\label{sec:experiments}

\subsection{Experimental Setup}
\label{sec:exp_setup}

\noindent\textbf{Datasets.}
Following prior federated VLM adaptation~\cite{guo2023pfedprompt,fangfedpha2025}, we evaluate FedIBS on three groups of benchmarks. 
For single-domain CLIP transfer, we use Caltech101~\cite{fei2004learning}, Flowers102~\cite{nilsback2008automated}, UCF101~\cite{soomro2012ucf101}, StanfordCars~\cite{krause2013cars}, and SUN397~\cite{xiao2010sun}, each under a pathological non-IID class partition. 
For multi-domain shift, we use Office31~\cite{saenko2010adapting}, OfficeHome~\cite{venkateswara2017deep}, and DomainNet~\cite{peng2019moment}, treating each domain as a separate client. In particular, we use 10 selected classes from DomainNet for training to construct a tractable multi-domain federated evaluation. 
For standard federated learning benchmarks, we leverage CIFAR-10 and CIFAR-100~\cite{krizhevsky2010convolutional} with a Dirichlet partition ($\beta=0.5$) across 100 clients.

\noindent\textbf{Baselines.}
We compare FedIBS against zero-shot CLIP~\cite{radford2021learningtransferablevisualmodels}, the prompt-based federated VLM methods PromptFL~\cite{guo2024promptfl}, FedOTP~\cite{li2024fedotp}, FedPGP~\cite{cui2024harmonizing}, and FedPHA~\cite{fangfedpha2025}, as well as the adapter-based method FedDAT~\cite{chen2024feddat}. 
All baselines are evaluated under the same backbone, data partitions, and federated protocol.

\noindent\textbf{Implementation details.}
All methods employ frozen CLIP encoders with ViT-B/16~\cite{dosovitskiy2020image} as the default backbone. 
We set the number of local epochs to $E=3$ and communication rounds to $R=50$, except on CIFAR-10/100 where $R=25$. 
The batch size is 32 for training and 128 for testing. 
Unless otherwise stated, we use $\alpha=0.8$, $\lambda_{\mathrm{kd}}=1.0$, and $\lambda_{\mathrm{prox}}=0.1$. 
During inference, each client uses its personalized model,
combining the globally aggregated shareable bias blocks
with locally retained personalized blocks. We report
the mean test accuracy across clients and communication rounds. All experiments are conducted on a single NVIDIA A100 GPU with 40GB memory.

\begin{table*}[t]
\caption{\textbf{Comparison with state-of-the-art (SOTA) methods on single-domain datasets across 10 clients.}
All methods are evaluated under the same 16-shot setting.}
\label{tab:single_domain}
\vskip 0.08in
\centering
\small
\setlength{\tabcolsep}{5pt} 
\renewcommand{\arraystretch}{1.03} 
\resizebox{\linewidth}{!}{
\begin{tabular}{>{\raggedright\arraybackslash}p{4.5cm}@{\hspace{3pt}}|@{\hspace{3pt}}ccccc}
\toprule
\textbf{Methods} & \textbf{Caltech101} & \textbf{Flowers102} & \textbf{UCF101} & \textbf{StanfordCars} & \textbf{SUN397} \\
\midrule CLIP & 92.02 $\pm$ 0.23 & 67.79 $\pm$ 0.18 & 65.06 $\pm$ 0.41 & 65.60 $\pm$ 0.36 & 62.58 $\pm$ 0.29 \\
PromptFL & 93.22 $\pm$ 0.47 & 88.75 $\pm$ 0.68 & 73.43 $\pm$ 1.12 & 67.31 $\pm$ 0.83 & 68.91 $\pm$ 0.61 \\
FedOTP & 98.48 $\pm$ 0.12 & 99.42 $\pm$ 0.09 & 90.28 $\pm$ 0.54 &  91.73$\pm$ 0.37 & 91.89 $\pm$ 0.28 \\
FedPGP & 98.93 $\pm$ 0.31 & 99.53 $\pm$ 0.16 & 95.68 $\pm$ 0.48 & 97.06 $\pm$ 0.26 & 92.89 $\pm$ 0.43 \\
FedPHA & 99.04 $\pm$ 0.11 & 99.44 $\pm$ 0.08 & 95.66 $\pm$ 0.34 & 97.21 $\pm$ 0.19 & 93.64 $\pm$ 0.27 \\
FedDAT & 98.83 $\pm$ 0.24 & 99.43 $\pm$ 0.13 & 95.63 $\pm$ 0.39 & 96.12 $\pm$ 0.32 & 93.57 $\pm$ 0.36 \\
\midrule
\textbf{FedIBS (Ours)} & \textbf{99.14 $\pm$ 0.14} & \textbf{99.60 $\pm$ 0.09} & \textbf{97.03 $\pm$ 0.28} & \textbf{97.51 $\pm$ 0.23} & \textbf{94.67 $\pm$ 0.31} \\
\bottomrule
\end{tabular}
}
\vskip -0.10in
\end{table*}

\subsection{Performance Comparison}
\label{sec:perf}

\paragraph{Single-domain CLIP transfer under non-IID data.}
We first compare FedIBS with representative federated prompt- and adapter-tuning baselines on single-domain CLIP transfer benchmarks under the 16-shot setting. 
Table~\ref{tab:single_domain} reports mean accuracy and standard deviation over three seeds on Caltech101, Flowers102, UCF101, StanfordCars, and SUN397.
FedIBS achieves the best performance on all datasets, with particularly clear gains on UCF101 and SUN397, showing that intrinsic bias-only tuning outperforms additive prompt or adapter designs without modifying the backbone.
Table~\ref{tab:cost_comm} further compares parameter efficiency.
FedIBS trains only the compact FFN output-bias subspace locally, but communicates exclusively the Fisher-selected shareable blocks, reducing the communicated parameters to 2.05K per client and the communication cost to 4KB per client.

\begin{table*}[t]
\centering
\small
\setlength{\tabcolsep}{3pt}
\renewcommand{\arraystretch}{1.03}

\begin{minipage}[t]{0.50\textwidth}
\vspace{0pt}
\centering
\caption{\textbf{Trainable parameters and per-client communication cost.} FedIBS transmits only Fisher-selected shareable bias blocks.}
\label{tab:cost_comm}
\vskip 0.075in
\renewcommand{\arraystretch}{1.03}
\begin{tabular*}{\linewidth}{@{\extracolsep{\fill}}lcc@{}}
\toprule
\textbf{Methods} & \textbf{Trainable (K)} & \textbf{Comm. (KB)} \\
\midrule
PromptFL & 16.38 & 31 \\
FedOTP   & 16.38 & 31 \\
FedPGP   & 16.38 & 31 \\
FedPHA   & 16.38 & 31 \\
FedDAT   & 132.22 & 252 \\
\midrule
\textbf{FedIBS} & 15.36 & \textbf{4} \\
\bottomrule
\end{tabular*}
\end{minipage}%
\hfill%
\begin{minipage}[t]{0.46\textwidth}
\vspace{0pt}
\centering
\caption{\textbf{SOTA comparison on CIFAR-10 and CIFAR-100 across 100 clients.}}
\label{tab:dirichlet_results}
\vskip 0.08in
\renewcommand{\arraystretch}{1.03}
\begin{tabular*}{\linewidth}{@{\extracolsep{\fill}}lcc@{}}
\toprule
\textbf{Methods} & \textbf{CIFAR-10} & \textbf{CIFAR-100} \\
\midrule
CLIP     & 87.87 & 63.02 \\
PromptFL & 92.64 & 68.41 \\
FedOTP   & 93.87 & 77.17 \\
FedPGP   & 94.31 & 77.14 \\
FedPHA   & 94.71 & 75.44 \\
FedDAT   & 93.71 & 76.57 \\
\midrule
\textbf{FedIBS} & \textbf{95.51} & \textbf{81.10} \\
\bottomrule
\end{tabular*}
\end{minipage}

\vspace{-0.08in}
\end{table*}

\begin{figure*}[!t]
    \centering
    \includegraphics[width=\textwidth]{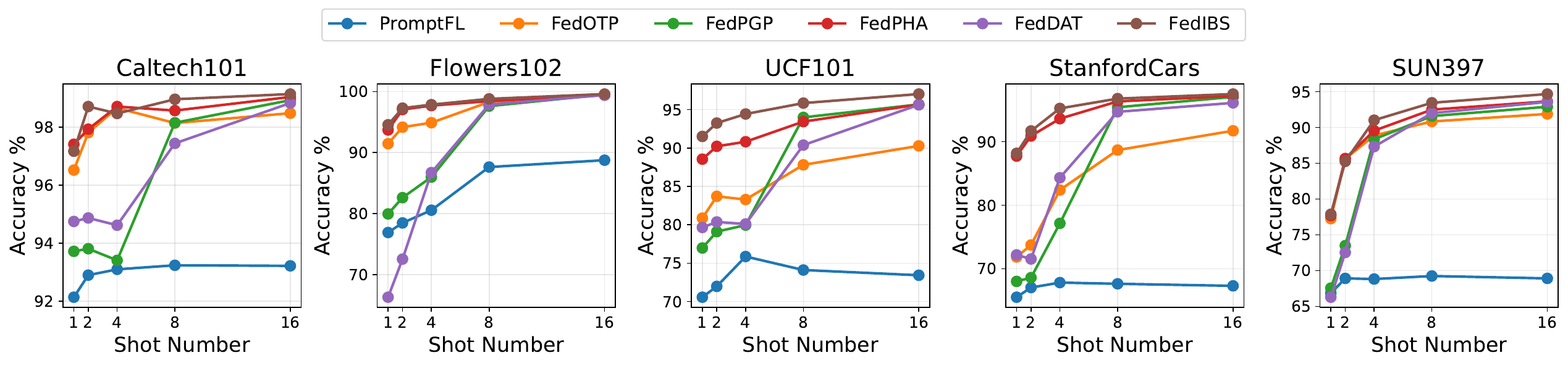}
    \caption{\textbf{Impact of the number of shots.}
    Accuracy comparison under varying numbers of shots on single-domain CLIP transfer datasets.}
    \label{fig:shots_curve}
\end{figure*}

\paragraph{Impact of the number of shots.}
We further investigate the effect of varying the number of shots per class from 1 to 16 on the single-domain CLIP transfer datasets. 
As shown in Figure~\ref{fig:shots_curve}, FedIBS consistently delivers strong performance across all shot settings, with the most pronounced  advantage in the extreme few-shot regime.
The gaps narrow as more local supervision becomes available, while FedIBS remains competitive throughout.

\paragraph{Robustness to label distribution shift.}
We further examine robustness under label distribution shift using CIFAR-10 and CIFAR-100, partitioned across 100 clients with a Dirichlet distribution ($\beta=0.5$). 
As reported in Table~\ref{tab:dirichlet_results}, FedIBS attains the highest accuracy on both datasets, demonstrating that the proposed bias-only interface remains effective under severe label heterogeneity and a larger federation scale.

\paragraph{Cross-domain robustness.} 
We next evaluate cross-domain robustness on Office31, OfficeHome, and DomainNet, where each domain is treated as an individual client. 
Table~\ref{tab:multi_domain_full} reports both per-domain and average accuracies.
FedIBS achieves the highest average accuracy on all three benchmarks, confirming its strong robustness under feature-distribution heterogeneity.

\begin{table*}[t]
\caption{\textbf{Comparison with SOTA methods on Office31, OfficeHome, and DomainNet.}
Each domain is treated as an individual client. DomainNet is evaluated on 10 selected classes.}
\label{tab:multi_domain_full}
\vskip 0.08in
\centering
\scriptsize
\setlength{\tabcolsep}{2.6pt}
\renewcommand{\arraystretch}{1.05}

\resizebox{\textwidth}{!}{
\begin{tabular}{>{\raggedright\arraybackslash}p{3.2cm}@{\hspace{2pt}}|@{\hspace{2pt}}cccc@{\hspace{2pt}}|@{\hspace{2pt}}ccccc@{\hspace{2pt}}|@{\hspace{2pt}}ccccccc}
\toprule
\textbf{Methods}
& \multicolumn{4}{c|}{\textbf{Office31}}
& \multicolumn{5}{c|}{\textbf{OfficeHome}}
& \multicolumn{7}{c}{\textbf{DomainNet}} \\
\cmidrule(lr){2-5}\cmidrule(lr){6-10}\cmidrule(lr){11-17}
& \textbf{A} & \textbf{W} & \textbf{D} & \textbf{AVG}
& \textbf{A} & \textbf{C} & \textbf{P} & \textbf{R} & \textbf{AVG}
& \textbf{C} & \textbf{I} & \textbf{P} & \textbf{Q} & \textbf{R} & \textbf{S} & \textbf{AVG} \\
\midrule
CLIP
& 81.14 & 72.45 & 73.42 & 75.67
& 84.5 & 66.05 & 89.51 & 89.77 & 82.46
& 96.32 & 75.1 & 96.31 & 62.53 & 97.61 & 97.43 & 87.55 \\

PromptFL
& 89.35 & 90.81 & 94.3 & 91.49
& 86.11 & 77.11 & 94.79 & 93.01 & 87.76
& 96.85 & 80.78 & 96.18 & 79.89 & 97.88 & 96.65 & 91.37 \\

FedOTP
& 86.26 & 97.75 & 97.46 & 93.82
& 80.7 & 77.72 & 92.94 & 88.41 & 84.94
& 97.41 & 80.63 & 96.76 & 87.00 & 97.90 & 97.09 & 92.79 \\

FedPGP
& 89.71 & 98.57 & 99.11 & 95.79
& 88.22 & 78.94 & 96.05 & \textbf{94.29} & 89.37
& 97.58 & 85.04 & 97.26 & 87.34 & 98.42 & 98.31 & 93.99 \\

FedPHA
& 89.35 & \textbf{99.79} & 99.36 & 96.16
& 87.1 & 80.02 & \textbf{96.18} & 93.24 & 89.13
& 97.69 & 85.15 & 98.02 & 89.1 & \textbf{98.62} & 98.36 & 94.49 \\

FedDAT
& 89.07 & 98.36 & 97.59 & 95.00
& 87.97 & 78.05 & 95.21 & 93.35 & 88.64
& 97.46 & 84.82 & 97.52 & 86.70 & 98.59 & 98.16 & 93.87 \\

\midrule
\textbf{FedIBS (Ours)}
& \textbf{89.92} & 99.59 & \textbf{100} & \textbf{96.50}
& \textbf{88.42} & \textbf{83.3} & 96.05 & 93.01 & \textbf{90.20}
& \textbf{98.02} & \textbf{85.37} & \textbf{98.48} & \textbf{92.72} & 98.46 & \textbf{98.53} & \textbf{95.26} \\
\bottomrule
\end{tabular}
}
\vskip -0.10in
\end{table*}


\subsection{Ablation Studies and Analysis}
\label{sec:ablation}

\paragraph{Intrinsic adaptation space.}
Table~\ref{tab:intrinsic_space} compares several candidate intrinsic parameterizations before communication masking. 
Tuning all biases achieves the highest average accuracy, but at the cost of 171,008 trainable parameters. 
In contrast, restricting tuning to FFN output biases ($b_2$ only) yields a competitive accuracy of 79.48\% with merely 15,360 parameters, while one-sided image- or text-only projection bias variants perform substantially worse. 
Although tuning both $b_1$ and $b_2$ (denoted FFN bias tuning) provides a slight improvement over tuning $b_2$ alone, the gain is marginal compared to the roughly five‑fold increase in trainable parameters. 
We therefore adopt FFN output bias as the intrinsic adaptation space of FedIBS, striking a favorable accuracy-efficiency trade-off.

\begin{table*}[t]
\centering
\small
\setlength{\tabcolsep}{3pt}
\renewcommand{\arraystretch}{1.03}

\makebox[\textwidth][l]{%
\begin{minipage}[t]{0.55\textwidth}
\centering
\caption{\textbf{Intrinsic parameterization ablation.}
Comparison of local trainable bias subsets before communication masking.}
\vskip 0.08in
\label{tab:intrinsic_space}
\renewcommand{\arraystretch}{1.03}
\begin{tabular*}{\linewidth}{@{\extracolsep{\fill}}lcc@{}}
\toprule
\textbf{Intrinsic Space} & \textbf{Params} & \textbf{Avg.} \\
\midrule
All Bias Terms   & 171,008 & 80.50 \\
FFN Output Bias  & 15,360  & 79.48 \\
FFN Bias         & 76,800  & 79.54 \\
Image Proj. Bias & 9,216   & 76.70 \\
Text Proj. Bias  & 6,144   & 76.62 \\
\bottomrule
\end{tabular*}
\end{minipage}%
\hfill
\begin{minipage}[t]{0.4\textwidth}
\centering
\caption{\textbf{Blockwise partition ablation.}
Accuracy comparison of shareable--personalized partition strategies.}
\vskip 0.08in
\label{tab:partition_strategy}
\renewcommand{\arraystretch}{1.03}
\begin{tabular*}{\linewidth}{@{\extracolsep{\fill}}lc@{}}
\toprule
\textbf{Partition} & \textbf{UCF101} \\
\midrule
All-Shared & 72.65 \\
RandomMask & 94.29 \\
FedIBS & 97.03 \\
\bottomrule
\end{tabular*}
\end{minipage}%
}

\end{table*}

\paragraph{Blockwise partition.}
Table~\ref{tab:partition_strategy} evaluates the effect
of the shared/personalized partition on UCF101.
The All-Shared baseline, which aggregates all intrinsic
bias blocks, reaches only 72.65\% accuracy, confirming
that na\"ively synchronizing every block can severely
degrade client-specific adaptation.
RandomMask improves the result to 94.29\%, indicating
that separating shared and personalized parameters
is beneficial, even without a principled selection
criterion. FedIBS further raises the accuracy to
97.03\%, demonstrating that its advantage stems not
from sparsity alone, but from the Fisher-guided
identification of which bias blocks should be shared
and which should remain personalized.

\section{Conclusion}
\label{sec:conclusion}

We presented FedIBS, a module-free framework for federated VLM adaptation that fine-tunes only the FFN output biases of pretrained CLIP encoders.
Rather than introducing external prompts or adapters, FedIBS operates on a compact intrinsic parameter space and adds zero inference latency.
To make this intrinsic interface robust under client heterogeneity, FedIBS employs Fisher-guided progressive masking to disentangle shareable and personalized bias blocks, enabling sparse communication while preserving local adaptation.
Experiments across diverse federated VLM benchmarks demonstrate that FedIBS consistently improves accuracy over recent prompt- and adapter-based baselines while substantially reducing communication cost.
These results indicate that intrinsic bias-block selection provides a promising direction for efficient and deployment-friendly federated adaptation of large VLMs.

\section*{Limitations}

Our experiments primarily focus on CLIP-based adaptation
under largely static federated settings. Although FedIBS
substantially reduces communication costs, Fisher estimation introduces additional client-side computation.
Extending FedIBS to broader VLM architectures and dynamic
client populations remains an important direction for
future work.

\section*{Acknowledgements and Disclosures}

\noindent\textbf{Funding.}
This work was supported by the Shandong Provincial Key Research
and Development Program under Grant 2024CXGC010113,
the NSFC
under Grant 62402256,
the Shandong Provincial Natural Science Foundation of China
under Grant ZR2024MF100,
the Taishan Scholars Program under Grants tsqn202408239
and tsqn202312231,
the Pilot Project for the Integration of Science, Education
and Industry of Qilu University of Technology
(Shandong Academy of Sciences) under Grant 2026ZDCX02,
and the Research Project of Quancheng Laboratory, China
under Grants QCL20250201 and QCL20250302.

\medskip
\noindent\textbf{Competing Interests.}
The authors declare no competing interests.


\bibliography{example_paper}
\bibliographystyle{plainnat}

\newpage
\onecolumn
\appendix
\section{Additional Theoretical Analysis}
\label{app:theory}

This appendix presents detailed proofs of
Theorem~\ref{thm:bias_complexity} and
Lemma~\ref{lem:fisher_sensitive}.
The former follows a dimension-dependent
generalization analysis, while the latter
uses a local second-order approximation.

\subsection{Proof of Theorem 3.1}

For client $k$, define
\[
\Delta_k(h)
=
L_{D_k}(h)-L_{\widehat{D}_k}(h).
\]

Since $\lambda$ belongs to the probability
simplex $\Delta_K$, we have
\begin{equation}
\begin{aligned}
\varepsilon(h)
&=
\sup_{\lambda\in\Delta_K}
\left|
\sum_{k=1}^{K}\lambda_k\Delta_k(h)
\right|\\
&=
\max_{1\leq k\leq K}
|\Delta_k(h)|.
\end{aligned}
\label{eq:mixture_gap_proof}
\end{equation}
Therefore, it suffices to establish a uniform
generalization bound across all clients.

Consider a hypothesis class $\mathcal{H}_m$
parameterized by an $m$-dimensional vector
$u\in\mathbb{R}^{m}$ satisfying $\|u\|_2\leq R$.
Assume that the loss takes values in $[0,M]$
and is uniformly $L$-Lipschitz with respect to $u$.

For $n\geq 2$, an $R/n$-cover of the parameter
ball has cardinality bounded by
\[
|\mathcal{N}_m|\leq(3n)^m.
\]

For any fixed hypothesis and client $k$ with
$n_k\geq n$ independent training samples,
Hoeffding's inequality yields
\begin{equation}
\Pr\left(
|\Delta_k(h)|>t
\right)
\leq
2\exp\left(
-\frac{2nt^2}{M^2}
\right).
\label{eq:hoeffding_theory}
\end{equation}

Applying a union bound over the covering points,
all $K$ clients, and both hypothesis classes,
with probability at least $1-\delta$, we obtain
\begin{equation}
\max_{\substack{
u\in\mathcal{N}_m\\
1\leq k\leq K}}
|\Delta_k(h_u)|
\leq
M\sqrt{
\frac{
m\log(3n)+\log(4K/\delta)
}{2n}
}.
\label{eq:covering_theory}
\end{equation}

For an arbitrary parameter vector $u$, let
$\widetilde{u}$ be its nearest covering point.
By the Lipschitz assumption, the population
and empirical loss differences introduced
by this approximation are each bounded by
$LR/n$.

Consequently,
\begin{equation}
\sup_{h\in\mathcal{H}_m}\varepsilon(h)
\leq
\frac{2LR}{n}
+
M\sqrt{
\frac{
m\log(3n)+\log(4K/\delta)
}{2n}
}.
\label{eq:uniform_complexity}
\end{equation}

For bias-only tuning, the adaptation dimension is
\[
m_b=d.
\]
Substituting $m=d$ into
Eq.~\eqref{eq:uniform_complexity} gives
\begin{equation}
\sup_{h\in\mathcal{H}_b}\varepsilon(h)
\leq
\frac{2LR}{n}
+
M\sqrt{
\frac{
d\log(3n)+\log(4K/\delta)
}{2n}
}.
\label{eq:bias_complexity_proof}
\end{equation}

For full FFN output-projection tuning,
the trainable parameters consist of
$W_2\in\mathbb{R}^{d\times r}$ and
$b_2\in\mathbb{R}^{d}$. Therefore,
\[
m_{\mathrm{FFN}}=dr+d.
\]

Applying the same bound yields
\begin{equation}
\sup_{h\in\mathcal{H}_{\mathrm{FFN}}}
\varepsilon(h)
\leq
\frac{2LR}{n}
+
M\sqrt{
\frac{
(dr+d)\log(3n)+\log(4K/\delta)
}{2n}
}.
\label{eq:ffn_complexity_proof}
\end{equation}

For fixed $K$ and common regularity constants,
these inequalities yield the simplified
dimension-dependent bounds stated in
Theorem~\ref{thm:bias_complexity}.

The leading dimension-dependent terms in
the two upper bounds scale as $\sqrt{d}$
and $\sqrt{dr+d}$, respectively.
Their ratio is $\sqrt{r+1}$, indicating
a lower complexity upper bound
for bias-only adaptation.

The above analysis considers a representative
FFN output projection. For multiple FFN layers,
the corresponding trainable parameter dimensions
are summed across the considered layers.

\subsection{Proof of Lemma 3.2}

Let $\phi_k^\star$ denote a local optimum
of the objective $L_k(\phi)$.
For a sufficiently small perturbation $\delta$,
the second-order Taylor expansion gives
\begin{equation}
\begin{aligned}
L_k(\phi_k^\star+\delta)
-L_k(\phi_k^\star)
&=
\frac{1}{2}
\delta^\top H_k\delta\\
&\quad+
o(\|\delta\|_2^2),
\end{aligned}
\label{eq:taylor_fisher}
\end{equation}
where the first-order term vanishes because
$\nabla L_k(\phi_k^\star)=0$.

We consider synchronizing an entire
FFN output-bias block $B_j$
with the corresponding global parameters.
Define the block-restricted perturbation as
\[
\delta_a=
\begin{cases}
\phi_a^{(t)}-\phi_{k,a}^{\star},
& a\in B_j,\\
0, & a\notin B_j.
\end{cases}
\]

Substituting the perturbation into the
local quadratic approximation gives
\begin{equation}
\Delta L_{k,B_j}
\approx
\frac{1}{2}
\delta_{B_j}^{\top}
H_{k,B_jB_j}
\delta_{B_j}.
\label{eq:block_quadratic}
\end{equation}

Under the local diagonal curvature approximation
\[
H_{k,B_jB_j}
\approx
\operatorname{diag}
\left(
\{I_{k,a}\}_{a\in B_j}
\right),
\]
the block-level synchronization cost becomes
\begin{equation}
\Delta L_{k,B_j}
\approx
\frac{1}{2}
\sum_{a\in B_j}
I_{k,a}
\left(
\phi_a^{(t)}
-\phi_{k,a}^{\star}
\right)^2.
\label{eq:block_fisher_proof}
\end{equation}

The empirical Fisher score of an
FFN output-bias block is aggregated as
\[
I_{k,B_j}
=
\sum_{a\in B_j}I_{k,a}.
\]

The resulting approximation relates
blockwise Fisher sensitivity to the
local loss change induced by
global synchronization.
Thus, Fisher-guided block selection
provides a local sensitivity-based
criterion for retaining important
bias blocks as personalized parameters.

\section{Additional Experimental Analyses}
\label{app:intrinsic_controls}

Unless otherwise specified, all experiments in this section
are conducted on UCF101 using CLIP ViT-B/16 under the
16-shot setting with 10 clients and 50 communication rounds.

\subsection{Equal-Budget Intrinsic Adaptation Comparison}

To investigate whether the effectiveness of FFN output-bias
tuning can be attributed solely to its compact parameter
budget, we compare three intrinsic adaptation interfaces.
Random-All-15.36K randomly selects trainable scalar
parameters across the CLIP backbone, while
Random-output-weight-15.36K selects scalar parameters
from FFN output-projection weights. In contrast,
FedAvg-output-bias tunes the complete FFN output-projection
bias vectors. All three methods update 15,360 scalar
parameters, and accuracy is averaged over communication
rounds.

\begin{table}[htbp]
\centering
\caption{Comparison of equal-budget intrinsic adaptation methods.}
\label{tab:equal_budget_intrinsic}
\small
\begin{tabular}{lcc}
\toprule
Method & Trainable (K) & Round-avg. Acc. (\%) \\
\midrule
Random-All-15.36K           & 15.36 & 69.28 \\
Random-output-weight-15.36K & 15.36 & 69.25 \\
\textbf{FedAvg-output-bias} & 15.36 & \textbf{77.02} \\
\bottomrule
\end{tabular}
\end{table}

As shown in Table~\ref{tab:equal_budget_intrinsic},
FedAvg-output-bias achieves 77.02\% round-averaged
accuracy, outperforming Random-All-15.36K and
Random-output-weight-15.36K by 7.74 and 7.77
percentage points, respectively. These results
indicate that intrinsic adaptation depends not only
on parameter dimensionality but also on the structural
location of trainable parameters, supporting our
choice of FFN output biases.

\subsection{Personalization Strategy Comparison}
\label{app:personalization_comparison}

To further evaluate Fisher-guided personalization,
we compare FedIBS with Local-output-bias,
Ditto-output-bias, and RandomMask-output-bias
operating on the same FFN output-bias subspace.

Local-output-bias performs independent local
adaptation without communication, while
Ditto-output-bias applies personalized federated
optimization. RandomMask-output-bias replaces
Fisher-guided selection with a fixed random
block ordering, while matching the personalized
visual and textual block counts and communication
budget of FedIBS for each client and round.

Accuracy is evaluated at the final communication
round. Communication is reported as the nominal
uplink cost per client per round in KB, consistent
with the main comparison.

\begin{table}[htbp]
\centering
\caption{Comparison of personalization strategies.}
\label{tab:personalization_comparison}
\small
\setlength{\tabcolsep}{5pt}
\begin{tabular}{lccc}
\toprule
Method & Final Acc. (\%) & Worst (\%) & Comm. (KB) \\
\midrule
Local-output-bias      & 97.01 & 92.80 & 0 \\
Ditto-output-bias      & 97.07 & \textbf{93.91} & 31 \\
RandomMask-output-bias & 97.10 & 93.35 & 4 \\
\textbf{FedIBS}         & \textbf{97.24} & 93.63 & \textbf{4} \\
\bottomrule
\end{tabular}
\end{table}

As shown in Table~\ref{tab:personalization_comparison},
FedIBS achieves the highest final-round mean
personalized accuracy of 97.24\%. Compared with
Ditto-output-bias, FedIBS improves accuracy by
0.17 percentage points while requiring substantially
less communication. Under the matched communication
budget, FedIBS outperforms RandomMask-output-bias
by 0.14 and 0.28 percentage points in mean and
worst-client accuracy, respectively.
These results support the effectiveness of
Fisher-guided block selection.

\subsection{Visual and Text Representation Analysis}
\label{app:representation_analysis}

To examine the effects of different adaptation
interfaces on pretrained representations, we
compare PromptFL and FedIBS against frozen CLIP.
We measure visual and textual representation
similarity using centered kernel alignment (CKA),
together with feature drift relative to the
pretrained model. The analysis uses the same
505 images and 101 class texts, with representations
extracted at the final communication round.
We denote image and text feature drift by
$D_v$ and $D_t$, respectively.

\begin{table}[htbp]
\centering
\caption{Visual and textual representation analysis.}
\label{tab:representation_analysis}
\small
\setlength{\tabcolsep}{5pt}
\begin{tabular}{lcccc}
\toprule
Method & Visual CKA & Text CKA & $D_v$ & $D_t$ \\
\midrule
PromptFL & 1.0000 & 0.6726 & 0.0000 & 0.5919 \\
FedIBS   & 0.9834 & 0.9346 & 0.0317 & 0.0320 \\
\bottomrule
\end{tabular}
\end{table}

As shown in Table~\ref{tab:representation_analysis},
PromptFL preserves the original visual representations
while substantially modifying textual representations.
In contrast, FedIBS produces measurable changes in
both visual and textual features through intrinsic
FFN output-bias adaptation. These findings highlight
the ability of FedIBS to directly adapt internal
visual representations under heterogeneous client
distributions.

\subsection{Personalization-Budget Sensitivity}
\label{app:personalization_budget}

We investigate the effect of the personalization
budget $\alpha$, which determines the maximum
proportion of FFN output-bias blocks retained locally.
We vary $\alpha$ from 0 to 1 and report round-averaged accuracy together with the nominal uplink cost per client per round in KB.

\begin{table}[htbp]
\centering
\caption{Effect of the personalization budget $\alpha$.}
\label{tab:personalization_budget}
\small
\begin{tabular}{ccc}
\toprule
$\alpha$ & Round-avg. Acc. (\%) & Comm. (KB) \\
\midrule
0.0 & 73.49 & 30.06 \\
0.2 & 96.42 & 24.91 \\
0.5 & 96.66 & 14.84 \\
0.8 & \textbf{96.84} & 4.00 \\
1.0 & 96.79 & \textbf{0.29} \\
\bottomrule
\end{tabular}
\end{table}

As shown in Table~\ref{tab:personalization_budget},
increasing $\alpha$ substantially improves personalized
accuracy while reducing communication costs.
Accuracy increases rapidly at smaller budgets and
remains stable as more blocks are personalized.
The default $\alpha=0.8$ achieves the highest
round-averaged accuracy of 96.84\% with 4.00 KB
communication per client per round, providing
a favorable accuracy--communication trade-off.

\subsection{Per-Client Accuracy Distribution}
\label{app:client_distribution}

To further evaluate personalization across
heterogeneous clients, we examine the distribution
of per-client test accuracy. We compare CLIP,
PromptFL, FedOTP, FedPGP, FedPHA, FedDAT, and
FedIBS. Each method is evaluated on the same
10 clients at the final communication round.

\begin{figure}[htbp]
\centering
\includegraphics[width=0.82\linewidth]
{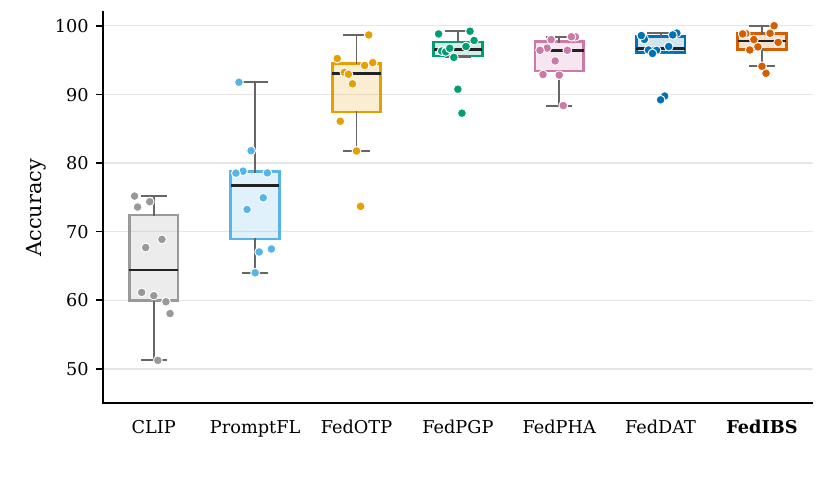}
\caption{Distribution of per-client test accuracy.}
\label{fig:client_distribution}
\end{figure}

As shown in Fig.~\ref{fig:client_distribution},
FedIBS exhibits a concentrated distribution of
final-round client accuracy. Its worst-client
accuracy reaches 93.63\%, compared with 89.20\%
for FedDAT, indicating stronger lower-tail performance.


\newpage

\section*{NeurIPS Paper Checklist}

\begin{enumerate}

\item {\bf Claims}
    \item[] Question: Do the main claims made in the abstract and introduction accurately reflect the paper's contributions and scope?
    \item[] Answer: \answerYes{}.
    \item[] Justification: The abstract and introduction state that FedIBS fine-tunes FFN projection biases and uses Fisher-guided masking for shareable/personalized blockwise partition, leading to reduced communication cost. These claims are supported by the methodology in Section~3, theoretical justification in Section~3.4 and Appendix~\ref{app:theory}, and experiments in Section~4.

\item {\bf Limitations}
    \item[] Question: Does the paper discuss the limitations of the work performed by the authors?
    \item[] Answer: \answerYes{}.
    \item[] Justification: The Limitations section discusses the evaluated model architectures, federated settings, and additional client-side computation.
    \item[] Guidelines:
    \begin{itemize}
        \item The answer \answerNA{} means that the paper has no limitation while the answer \answerNo{} means that the paper has limitations, but those are not discussed in the paper. 
        \item The authors are encouraged to create a separate ``Limitations'' section in their paper.
        \item The paper should point out any strong assumptions and how robust the results are to violations of these assumptions.
        \item The authors should reflect on the scope of the claims made.
        \item The authors should reflect on the factors that influence the performance of the approach.
        \item The authors should discuss the computational efficiency of the proposed algorithms and how they scale with dataset size.
        \item If applicable, the authors should discuss possible limitations of their approach to address problems of privacy and fairness.
        \item Reviewers will be specifically instructed to not penalize honesty concerning limitations.
    \end{itemize}

\item {\bf Theory assumptions and proofs}
    \item[] Question: For each theoretical result, does the paper provide the full set of assumptions and a complete (and correct) proof?
    \item[] Answer: \answerYes{}.
    \item[] Justification: Section~3.4 presents Theorem~3.1 and Lemma~3.2 with their assumptions. Appendix~\ref{app:theory} provides their detailed proofs.
    \item[] Guidelines:
    \begin{itemize}
        \item The answer \answerNA{} means that the paper does not include theoretical results. 
        \item All the theorems, formulas, and proofs in the paper should be numbered and cross-referenced.
        \item All assumptions should be clearly stated or referenced in the statement of any theorems.
        \item The proofs can either appear in the main paper or the supplemental material.
        \item Theorems and Lemmas that the proof relies upon should be properly referenced. 
    \end{itemize}

\item {\bf Experimental result reproducibility}
    \item[] Question: Does the paper fully disclose all the information needed to reproduce the main experimental results of the paper to the extent that it affects the main claims and/or conclusions of the paper?
    \item[] Answer: \answerYes{}.
    \item[] Justification: Section~4.1 specifies the datasets, partition protocols, baselines, backbone, number of clients, communication rounds, local epochs, batch sizes, and main hyperparameters used in the experiments.
    \item[] Guidelines:
    \begin{itemize}
        \item The answer \answerNA{} means that the paper does not include experiments.
        \item If the paper includes experiments, a \answerNo{} answer to this question will not be perceived well by the reviewers.
        \item If the contribution is a dataset and/or model, the authors should describe the steps taken to make their results reproducible or verifiable. 
        \item Reproducibility can be accomplished in various ways depending on the contribution.
    \end{itemize}

\item {\bf Open access to data and code}
    \item[] Question: Does the paper provide open access to the data and code, with sufficient instructions to faithfully reproduce the main experimental results, as described in supplemental material?
    \item[] Answer: \answerNo{}.
    \item[] Justification: All datasets used in this work
    are publicly available benchmarks and are properly
    cited. The implementation will be publicly released
    after code organization and documentation.
    \item[] Guidelines:
    \begin{itemize}
        \item The answer \answerNA{} means that paper does not include experiments requiring code.
        \item Please see the NeurIPS code and data submission guidelines.
        \item While we encourage the release of code and data, we understand that this might not be possible, so \answerNo{} is an acceptable answer.
        \item The instructions should contain the exact command and environment needed to run to reproduce the results.
        \item The authors should provide instructions on data access and preparation.
        \item The authors should provide scripts to reproduce all experimental results for the new proposed method and baselines.
        \item At submission time, to preserve anonymity, the authors should release anonymized versions if applicable.
        \item Providing as much information as possible in supplemental material is recommended.
    \end{itemize}

\item {\bf Experimental setting/details}
    \item[] Question: Does the paper specify all the training and test details necessary to understand the results?
    \item[] Answer: \answerYes{}.
    \item[] Justification: Section~4.1 reports the training and evaluation protocol, including datasets, non-IID partitions, backbone, communication rounds, local epochs, batch size, and hyperparameters.
    \item[] Guidelines:
    \begin{itemize}
        \item The answer \answerNA{} means that the paper does not include experiments.
        \item The experimental setting should be presented in the core of the paper to a level of detail that is necessary to appreciate the results.
        \item The full details can be provided either with the code, in appendix, or as supplemental material.
    \end{itemize}

\item {\bf Experiment statistical significance}
    \item[] Question: Does the paper report error bars suitably and correctly defined or other appropriate information about the statistical significance of the experiments?
    \item[] Answer: \answerYes{}.
    \item[] Justification: Table~\ref{tab:single_domain} reports mean accuracy and standard deviation over three seeds for the main single-domain CLIP transfer experiments.
    \item[] Guidelines:
    \begin{itemize}
        \item The answer \answerNA{} means that the paper does not include experiments.
        \item The authors should answer \answerYes{} if the results are accompanied by error bars, confidence intervals, or statistical significance tests.
        \item The factors of variability that the error bars are capturing should be clearly stated.
        \item The method for calculating the error bars should be explained.
        \item The assumptions made should be given.
        \item It should be clear whether the error bar is the standard deviation or the standard error of the mean.
        \item It is OK to report 1-sigma error bars, but one should state it.
        \item For asymmetric distributions, the authors should be careful not to show invalid symmetric error bars.
        \item If error bars are reported in tables or plots, the authors should explain how they were calculated.
    \end{itemize}

\item {\bf Experiments compute resources}
    \item[] Question: For each experiment, does the paper provide sufficient information on the computer resources needed to reproduce the experiments?
    \item[] Answer: \answerYes{}.
    \item[] Justification: Section~4.1 reports that all experiments are conducted on a single NVIDIA A100 GPU with 40GB memory. The main experimental protocol and hyperparameters are also specified in Section~4.1.
    \item[] Guidelines:
    \begin{itemize}
        \item The answer \answerNA{} means that the paper does not include experiments.
        \item The paper should indicate the type of compute workers CPU or GPU, internal cluster, or cloud provider.
        \item The paper should provide the amount of compute required for each experiment.
        \item The paper should disclose whether the full research project required more compute than the experiments reported.
    \end{itemize}
    
\item {\bf Code of ethics}
    \item[] Question: Does the research conducted in the paper conform, in every respect, with the NeurIPS Code of Ethics?
    \item[] Answer: \answerYes{}.
    \item[] Justification: The work uses public datasets and pretrained models, focuses on privacy-preserving federated adaptation, and does not involve human-subject experiments, private data collection, or unsafe data release.
    \item[] Guidelines:
    \begin{itemize}
        \item The answer \answerNA{} means that the authors have not reviewed the NeurIPS Code of Ethics.
        \item If the authors answer \answerNo{}, they should explain the special circumstances.
        \item The authors should make sure to preserve anonymity.
    \end{itemize}

\item {\bf Broader impacts}
    \item[] Question: Does the paper discuss both potential positive societal impacts and negative societal impacts of the work performed?
    \item[] Answer: \answerYes{}.
    \item[] Justification: FedIBS may reduce communication and deployment costs for privacy-preserving VLM adaptation. Potential negative impacts are mainly inherited from pretrained VLMs and downstream deployments, including bias, fairness, and misuse risks.
    \item[] Guidelines:
    \begin{itemize}
        \item The answer \answerNA{} means that there is no societal impact of the work performed.
        \item If the authors answer \answerNA{} or \answerNo{}, they should explain why.
        \item Examples of negative societal impacts include malicious or unintended uses, fairness considerations, privacy considerations, and security considerations.
        \item The conference expects that many papers will be foundational research and not tied to particular applications.
        \item The authors should consider possible harms arising from intended use, incorrect results, and misuse.
        \item If there are negative societal impacts, the authors could also discuss mitigation strategies.
    \end{itemize}
    
\item {\bf Safeguards}
    \item[] Question: Does the paper describe safeguards that have been put in place for responsible release of data or models that have a high risk for misuse?
    \item[] Answer: \answerNA{}.
    \item[] Justification: This work does not release a new high-risk pretrained model, image generator, scraped dataset, or private dataset. It evaluates an adaptation method on public benchmarks.
    \item[] Guidelines:
    \begin{itemize}
        \item The answer \answerNA{} means that the paper poses no such risks.
        \item Released models that have a high risk for misuse should be released with necessary safeguards.
        \item Datasets scraped from the Internet could pose safety risks.
        \item We encourage authors to make a best faith effort.
    \end{itemize}

\item {\bf Licenses for existing assets}
    \item[] Question: Are the creators or original owners of assets used in the paper properly credited and are the license and terms of use explicitly mentioned and properly respected?
    \item[] Answer: \answerYes{}.
    \item[] Justification: The paper cites the original works for CLIP and all datasets used in the experiments. All datasets are standard public benchmarks commonly used for academic research.
    \item[] Guidelines:
    \begin{itemize}
        \item The answer \answerNA{} means that the paper does not use existing assets.
        \item The authors should cite the original paper that produced the code package or dataset.
        \item The authors should state which version of the asset is used and, if possible, include a URL.
        \item The name of the license should be included for each asset.
        \item For scraped data, the copyright and terms of service should be provided.
        \item If assets are released, license and copyright information should be provided.
        \item If this information is not available online, the authors are encouraged to reach out to the asset's creators.
    \end{itemize}

\item {\bf New assets}
    \item[] Question: Are new assets introduced in the paper well documented and is the documentation provided alongside the assets?
    \item[] Answer: \answerNA{}.
    \item[] Justification: The paper does not introduce a new dataset or pretrained model asset. If code is released after acceptance, documentation and usage instructions will be provided.
    \item[] Guidelines:
    \begin{itemize}
        \item The answer \answerNA{} means that the paper does not release new assets.
        \item Researchers should communicate the details of the dataset/code/model as part of their submissions via structured templates.
        \item The paper should discuss whether and how consent was obtained from people whose asset is used.
        \item At submission time, remember to anonymize your assets if applicable.
    \end{itemize}

\item {\bf Crowdsourcing and research with human subjects}
    \item[] Question: For crowdsourcing experiments and research with human subjects, does the paper include the full text of instructions given to participants and screenshots, if applicable, as well as details about compensation?
    \item[] Answer: \answerNA{}.
    \item[] Justification: The paper does not involve crowdsourcing experiments or human-subject studies.
    \item[] Guidelines:
    \begin{itemize}
        \item The answer \answerNA{} means that the paper does not involve crowdsourcing nor research with human subjects.
        \item Including this information in the supplemental material is fine.
        \item According to the NeurIPS Code of Ethics, workers involved in data collection should be paid at least the minimum wage.
    \end{itemize}

\item {\bf Institutional review board (IRB) approvals or equivalent for research with human subjects}
    \item[] Question: Does the paper describe potential risks incurred by study participants, whether such risks were disclosed, and whether IRB approvals were obtained?
    \item[] Answer: \answerNA{}.
    \item[] Justification: The paper does not involve crowdsourcing or human-subject research, so IRB approval is not applicable.
    \item[] Guidelines:
    \begin{itemize}
        \item The answer \answerNA{} means that the paper does not involve crowdsourcing nor research with human subjects.
        \item Depending on the country, IRB approval may be required for human-subject research.
        \item Authors are expected to adhere to the NeurIPS Code of Ethics and institutional guidelines.
        \item For initial submissions, do not include information that would break anonymity.
    \end{itemize}

\item {\bf Declaration of LLM usage}
    \item[] Question: Does the paper describe the usage of LLMs if it is an important, original, or non-standard component of the core methods in this research?
    \item[] Answer: \answerNA{}.
    \item[] Justification: The core method does not use LLMs as an important, original, or non-standard component. Any use of writing or editing assistance, if applicable, does not affect the methodology, experiments, or scientific claims.
    \item[] Guidelines:
    \begin{itemize}
        \item The answer \answerNA{} means that the core method development does not involve LLMs as important, original, or non-standard components.
        \item Please refer to the NeurIPS LLM policy for what should or should not be described.
    \end{itemize}

\end{enumerate}
\end{document}